\documentclass[pdflatex,sn-mathphys-num]{sn-jnl}

\usepackage{graphicx}
\usepackage{amsmath,amssymb,amsfonts}
\usepackage{booktabs}
\usepackage{array}
\usepackage{tabularx}
\usepackage{multirow}
\usepackage{float}
\usepackage{placeins}
\usepackage{url}

\makeatletter
\providecommand{\headerps@out}[1]{}
\makeatother

\DeclareMathOperator{\Softplus}{Softplus}
\DeclareMathOperator{\Linear}{Linear}
\DeclareMathOperator{\SiLU}{SiLU}
\DeclareMathOperator{\GELU}{GELU}
\DeclareMathOperator{\Conv}{Conv}
\DeclareMathOperator{\MSConv}{MSConv}
\DeclareMathOperator{\AvgPool}{AvgPool}
\DeclareMathOperator{\BatchNorm}{BatchNorm}
\newcommand{\cmark}{\ensuremath{\checkmark}}

\begin{document}
\title[UC-DiffuMambaNet]{UC-DiffuMambaNet: a diffusion-aware Mamba--attention network for Mayo endoscopic severity grading in ulcerative colitis}

\author[1]{\fnm{Pan} \sur{Ma}}
\email{mapan@stu.ynu.edu.cn}
\author[1]{\fnm{Hao} \sur{Zhou}}
\email{zhouhao@ynu.edu.cn}
\author[1]{\fnm{Hao} \sur{Wu}}
\email{haowu\_sise@ynu.edu.cn}
\author[2]{\fnm{Yi} \sur{Li}}
\email{liyi6@kmmu.edu.cn}
\author*[1]{\fnm{Guowu} \sur{Yuan}}
\email{gwyuan@ynu.edu.cn}

\affil[1]{\orgdiv{School of Information Science and Engineering}, \orgname{Yunnan University}, \orgaddress{\city{Kunming}, \postcode{650504}, \country{China}}}

\affil[2]{\orgdiv{Department of Oncology}, \orgname{920th Hospital of Joint Logistics Support Force}, \orgaddress{\city{Kunming}, \postcode{650000}, \country{China}}}

\abstract{Reliable Mayo endoscopic severity grading is important for treatment selection and mucosal-healing assessment in ulcerative colitis (UC). However, automated grading is difficult because inflammatory signs are fine-grained, spatially diffuse, and ordinal. We propose a diffusion-aware Mamba-attention network for UC severity grading, called UC-DiffuMambaNet. UC-DiffuMambaNet contains three novel modules: (1) the Severity Mamba Mixer (SMM), which first enhances lesion-relevant tokens. It then uses dual-time-constant selective state-space modeling to preserve local lesion texture and carry attenuated inflammatory evidence across weak or discontinuous mucosal regions; (2) the Medical Window Attention (MWA), which further combines local window details with cross-window context from representative tokens, using a lesion-aware gate to balance local and global cues; and (3) the Auxiliary Hierarchical Classification Head (AHCH), which provides auxiliary coarse-to-fine ordinal regularization. On a private clinical dataset (Dataset A) and the public LIMUC dataset (Dataset B), UC-DiffuMambaNet achieved ACC/QWK/F1 scores of 91.49\%/96.39\%/90.93\% and 80.01\%/87.60\%/74.19\%, respectively. Ablation studies showed that SMM provided the largest single-module gain. SWA improved robustness on heterogeneous public images, and the hierarchical head served as an auxiliary ordinal constraint in the full model. This framework demonstrates potential as a computer-aided tool for endoscopic grading, assisting clinicians in more efficient and consistent UC severity assessment.}


\maketitle

\noindent\textbf{Title page information}

\noindent\textbf{Corresponding author:} Guowu Yuan

\noindent\textbf{E-mail:} gwyuan@ynu.edu.cn

\noindent\textbf{Telephone:} [+86 15808818878]

\noindent\textbf{Fax:} Not available

\noindent\textbf{Total manuscript word count:} approximately 4,831 by \texttt{texcount}, including the title page through figure legends

\noindent\textbf{Abstract word count:} 199

\noindent\textbf{Number of figures:} 10

\noindent\textbf{Number of tables:} 6

\bigskip

\section{Introduction}\label{sec:introduction}

Ulcerative colitis (UC) is a chronic relapsing inflammatory bowel disease in which mucosal inflammation is typically continuous and diffuse \cite{ref24}. Endoscopic assessment using the Mayo Endoscopic Score (MES) remains central to disease-activity evaluation, treatment selection, and mucosal-healing assessment \cite{ref1,ref24}. Recent work also indicates the potential of artificial intelligence for endoscopic remission assessment in UC \cite{ref2}. However, Manual scoring depends on the reader's experience and can exhibit limited inter-observer agreement \cite{ref3,ref25}. Automated grading is, therefore, clinically attractive, but UC is not a discrete object-recognition problem. The relevant visual evidence ranges from subtle vascular-pattern loss to extensive ulceration, and inflammatory activity often spreads across broad mucosal regions with indistinct boundaries \cite{ref4}. A clinically useful model must therefore recognize local lesion texture, estimate diffuse inflammatory extent, and avoid unsafe long-span ordinal errors.

Existing deep learning studies have improved UC endoscopic assessment, but their inductive biases do not fully match this pathology. Convolutional neural networks (CNNs) capture local textures and edges efficiently, and UC-specific CNN approaches such as UC-NFNet\cite{ref12} and CB-HRNet\cite{ref13} highlight grading-relevant regions or address class imbalance. Nevertheless, the effective receptive field of convolution remains limited, making it difficult to represent inflammation that accumulates across separated mucosal areas\cite{ref6}. Transformer and window-attention backbones improve contextual modeling \cite{ref7,ref15,ref16}; however, global self-attention is expensive at high resolution, whereas purely windowed designs can fragment lesion continuity across windows. These limitations are important in UC, where small erosions and their surrounding erythematous spread may jointly determine the MES grade.

Mamba-based state space models (SSMs) offer an efficient alternative, because they provide linear-time sequence modeling with long-range memory \cite{ref8,ref18}. Visual SSM variants, including VMamba, Vision Mamba, MedMamba, and MambaVision, have extended selective scanning and hybrid SSM--attention designs to image analysis \cite{ref19,ref20,ref21,ref22}. However, most visual SSMs emphasize geometric scanning coverage rather than disease-specific dynamics. In UC, inflammation can be viewed as a pathological process of diffusion and accumulation from lesion cores toward the surrounding mucosa. A single fixed time scale is therefore insufficient: the model must preserve high-frequency ulcer or erosion texture while also propagating low-frequency evidence of broad erythematous spread.

This study proposes UC-DiffuMambaNet, a diffusion-aware Mamba--attention network for MES grading. The main contributions are summarized as follows:

\begin{enumerate}
\item We propose the Severity Mamba Mixer (SMM) as the core component of UC-DiffuMambaNet. It first enhances suspicious lesion tokens. It then uses a dual-time-constant SSM to preserve local texture and carry attenuated inflammatory evidence across weak or visually discontinuous token positions. This models the spreading tendency of diffuse mucosal inflammation.

\item We introduce the Medical Window Attention (MWA) as a complementary local-global attention module. It combines local window attention with cross-window context from representative tokens. A lesion-aware gate then balances local and global cues. This design helps refine ulcer or erosion details, reduce window fragmentation, and suppress background-driven activation under heterogeneous endoscopic views.

\item We use the Auxiliary Hierarchical Classification Head (AHCH) as an auxiliary ordinal constraint for MES grading. It introduces coarse-to-fine feedback correction to reduce clinically undesirable long-span misclassifications while keeping the main narrative focused on diffusion-aware representation learning.
\end{enumerate}

Overall, the model is designed to preserve lesion-driven inflammatory evidence, refine local--global mucosal context, and regularize ordinal grading. The main hypothesis is simple: explicitly modeling diffuse inflammation should improve discrimination and ordinal consistency beyond generic backbone capacity.

\section{Methods}\label{sec:method}

\subsection{Overall architecture}

The proposed UC-DiffuMambaNet is a hybrid architecture built on MambaVision-T \cite{ref22}. It first captures local mucosal texture, then models the spatial spread of inflammatory evidence, and finally applies a lightweight ordinal constraint for grade prediction.

\begin{figure}[htbp]
\centering
\includegraphics[width=1.0\textwidth]{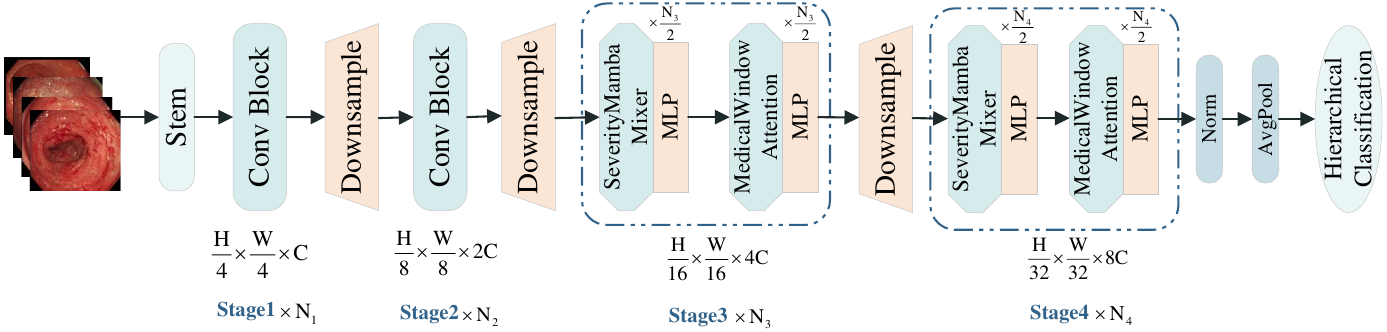}
\caption{Overall architecture of UC-DiffuMambaNet}\label{fig:overview}
\end{figure}

As shown in Fig.~\ref{fig:overview}, the network adopts a four-stage design. The first two stages use residual convolutional blocks and downsampling operations to extract stable low-level textures and edge features. In the last two stages, Severity Mamba Mixer (SMM) and Medical Window Attention (MWA) are alternately stacked using a Mamba-before-Attention organization. SMM exploits the linear-complexity advantage of SSMs to propagate lesion-enhanced token states with controlled decay, representing inflammatory diffusion and accumulation on the mucosal surface. MWA then refines details within each window, exchanges context through representative tokens, and uses a lesion-aware gate to fuse local and global cues. The final features are fed into an Auxiliary Hierarchical Classification Head (AHCH) that regularizes coarse-to-fine ordinal prediction and reduces the risk of long-span misclassification.

SMM and MWA are described in detail in Sections~\ref{sec:smm} and~\ref{sec:mwa}, respectively.

\subsection{Severity Mamba Mixer (SMM)}\label{sec:smm}

\begin{figure}[htbp]
\centering
\includegraphics[width=0.95\textwidth]{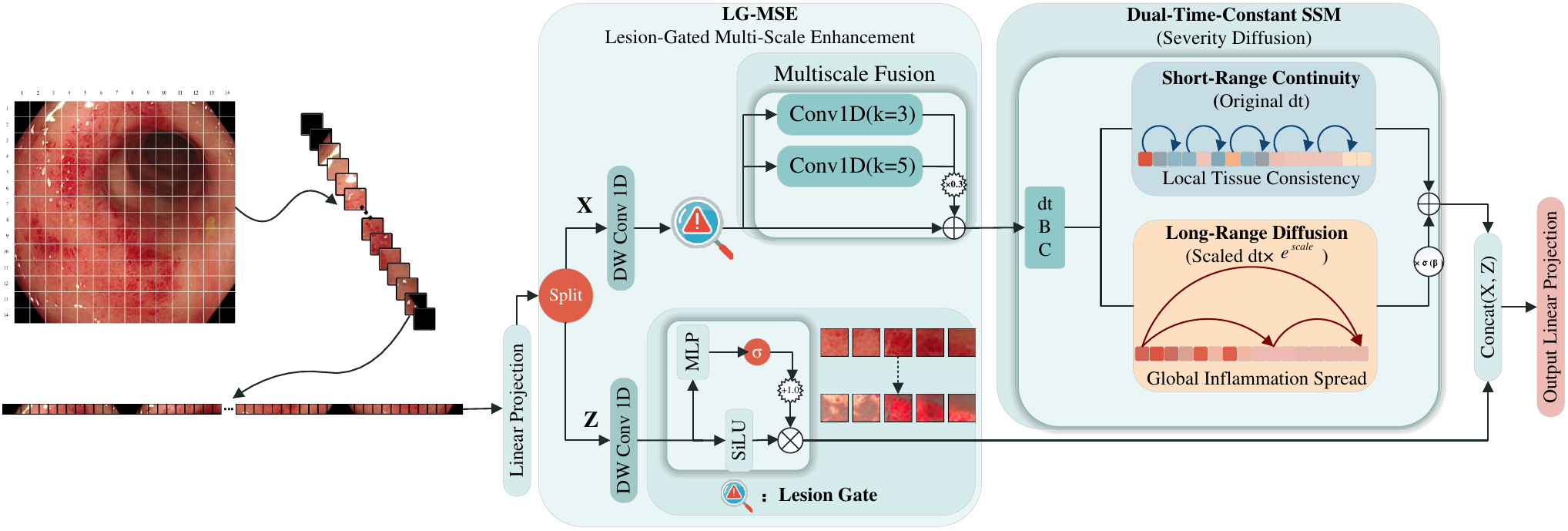}
\caption{Structure of Severity Mamba Mixer (SMM). LG-MSE performs lesion gating and multi-scale enhancement on input tokens. Dual-Time-Constant SSM uses short and long temporal scales to preserve local lesion texture and propagate attenuated inflammatory evidence in parallel. The fused output is concatenated with the gated branch and projected to the final output}\label{fig:smm}
\end{figure}

Inflammation in UC endoscopic images is often continuously distributed but visually uneven. Strong cues may appear at ulceration, bleeding, or erosion cores. In contrast, surrounding congestion and erythema can be weak, gradual, or partially interrupted by folds, illumination changes, and viewpoint variation. If feature aggregation is reset whenever an intermediate token is less salient, the model may underestimate the spreading tendency of inflammation. Therefore, we propose SMM to treat lesion-enhanced tokens as source terms. Recurrent state propagation is then used to retain attenuated pathological evidence along the token sequence. Its overall structure and data flow are shown in Fig.~\ref{fig:smm}. The module consists of LG-MSE and a Dual-Time-Constant Selective SSM. LG-MSE emphasizes lesion-related tokens and adds multi-scale residual enhancement. The dual-time-constant SSM then models short-range texture preservation and long-range evidence propagation in parallel.

\subsubsection{Lesion-enhanced preprocessing (LG-MSE)}

Given an input sequence $H_{\mathrm{in}}\in\mathbb{R}^{B\times L\times D}$, a linear layer first projects and expands it into two branches, $x$ and $z$. DepthwiseConv1D is applied to both branches to obtain local responses, denoted by $\hat{x}$ and $\hat{z}$. A lightweight gate then predicts positional-channel weights from these local responses:

\begin{equation}
\hat{\mathbf{x}}=\Conv_{1D}(\mathbf{x}),\qquad
\mathbf{w}_{x}=\sigma\bigl(\Linear(\GELU(\Linear(\hat{\mathbf{x}})))\bigr).
\label{eq:wgate}
\end{equation}

The $x$ branch is then amplified as

\begin{equation}
\mathbf{x}_{\mathrm{enhanced}}=\SiLU(\hat{\mathbf{x}})\odot(1+\mathbf{w}_{x}).
\label{eq:xenhanced}
\end{equation}
where $\odot$ denotes element-wise multiplication and $\sigma$ is the sigmoid function. The same operation yields $z_{\mathrm{enhanced}}$. Compared with direct multiplicative suppression, the form $(1+w_x)$ preserves basic textures while emphasizing suspicious lesion regions. It provides more reliable source terms for subsequent state propagation. In this way, propagation can start from high-response pathological tokens and retain attenuated evidence when adjacent tokens become less salient. A multi-scale residual enhancement is further added to the $x$ branch:

\begin{equation}
\mathbf{x}_{\mathrm{pre}}=\mathbf{x}_{\mathrm{enhanced}}+\lambda\cdot\MSConv(\mathbf{x}_{\mathrm{enhanced}}).
\label{eq:xpre}
\end{equation}
where MSConv uses depthwise $3\times1$ and $5\times1$ convolution kernels, and $\lambda$ is a fixed scaling factor set to 0.3 in the experiments. This step injects a multi-scale consistency prior before explicit diffusion modeling. It stabilizes short-range propagation and provides a more robust starting point for long-range spread.

\subsubsection{Dual-Time-Constant Selective SSM}

After obtaining the preprocessed feature $x_{\mathrm{pre}}$, we introduce a dual-time-constant selective SSM. The diffusion scale is expressed through learnable step-size modulation. This allows short-range local preservation and long-range inflammatory evidence propagation to be modeled in parallel. Specifically, input-dependent parameters are first generated for each position, and two differentiated pre-softplus step sizes are constructed:

\begin{equation}
\widetilde{\Delta}_{\mathrm{short}}=\Linear(\mathbf{x}_{\mathrm{pre}}),\qquad
\widetilde{\Delta}_{\mathrm{long}}=\widetilde{\Delta}_{\mathrm{short}}\cdot\exp(\alpha),\qquad
\Delta_k=\Softplus(\widetilde{\Delta}_k+b_{\Delta}).
\label{eq:deltas}
\end{equation}
where $k\in\{\mathrm{short},\mathrm{long}\}$, $b_{\Delta}$ is the learnable step-size bias, and $\alpha$ is a learnable scalar controlling the relative scale of the two branches. In the discretized SSM setting, different $\Delta$ values induce different state-transition strengths and effective decay behaviors. The long branch is used to maintain a more persistent pathological state, so that inflammatory evidence can continue with attenuation across weak or visually discontinuous token positions. Then, for each branch, zero-order hold (ZOH) discretization is applied:

\begin{equation}
\bar{A}_{k,t}=\exp(\Delta_{k,t} A),\qquad
\bar{B}_{k,t}=(\Delta_{k,t} A)^{-1}\bigl(\exp(\Delta_{k,t} A)-I\bigr)\cdot\Delta_{k,t} B_t.
\label{eq:zoh}
\end{equation}

State recurrence and output computation are then performed as

\begin{equation}
h_{k,t}=\bar{A}_{k,t}h_{k,t-1}+\bar{B}_{k,t}x_{\mathrm{pre},t},\qquad
y_{k,t}=C_t h_{k,t}+D x_{\mathrm{pre},t}.
\label{eq:ssm-recurrence}
\end{equation}

The two paths share $A$, $B$, $C$, $D$, and the input. They differ only in the time constant $\Delta_k$. In this way, cross-region inflammatory accumulation patterns can be learned by changing the temporal scale while keeping the parameter overhead controlled. Finally, the two scale-specific representations are fused through a gate:

\begin{equation}
y_{\mathrm{out}}=y_{\mathrm{short}}+\sigma(\beta)\cdot y_{\mathrm{long}}.
\label{eq:yout}
\end{equation}
where $\beta$ is initialized as a negative value. This makes the model prioritize short-range texture continuity in early training and gradually introduce long-range spreading contributions. The fused output is concatenated with the parallel branch $z_{\mathrm{enhanced}}$ along the channel dimension. An output projection then maps the result back to the original dimension, forming a joint representation of lesion texture, attenuated state memory, and diffuse inflammatory spread.

\subsection{Medical Window Attention (MWA)}\label{sec:mwa}

\begin{figure}[htbp]
\centering
\includegraphics[width=0.82\textwidth]{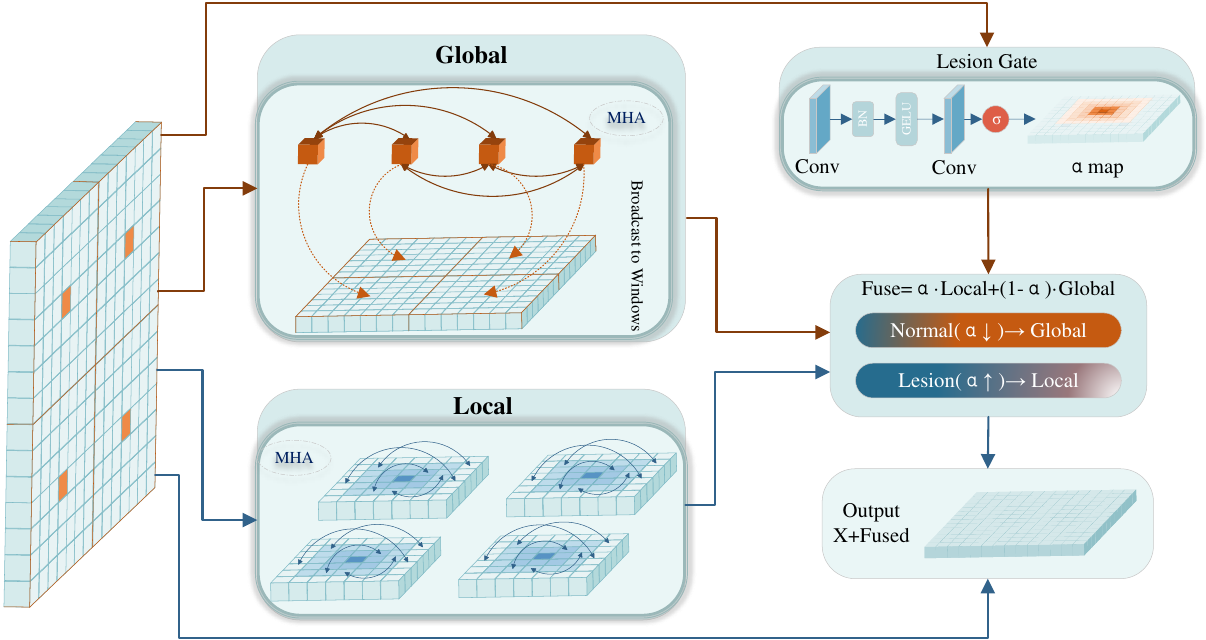}
\caption{Medical Window Attention. Intra-window attention extracts local details; window representative tokens perform global interaction and broadcasting; lesion gating generates an $\alpha$-map to fuse local and global representations}\label{fig:mwa}
\end{figure}

UC endoscopic grading strongly depends on refined local structures, such as ulcer margins and erosion textures. It also requires broader mucosal context. On two-dimensional high-resolution feature maps, direct global attention is computationally expensive. Pure window attention, however, may introduce cross-window inconsistency. To address this problem, we propose Medical Window Attention (MWA) (Fig.~\ref{fig:mwa}). It keeps window-level attention for local detail extraction. It then exchanges context through representative tokens and uses a lesion-aware gate to balance local and global information.

\subsubsection{Local window attention}

Given an input feature map $X\in\mathbb{R}^{H\times W\times C}$, it is partitioned into non-overlapping windows of size $M\times M$. Self-attention is computed within each window to obtain the local feature $X_{\mathrm{local}}$:

\begin{equation}
\operatorname{Attn}_{\mathrm{local}}(Q,K,V)=\operatorname{Softmax}\left(\frac{QK^{\top}}{\sqrt{d_k}}\right)V.
\label{eq:local-attn}
\end{equation}

\subsubsection{Cross-window global communication}

To establish cross-window connections without introducing pixel-level global attention, we average-pool each window to obtain representative tokens:

\begin{equation}
X_{\mathrm{reps}}=\AvgPool_{\mathrm{window}}(X).
\label{eq:window-reps}
\end{equation}

Global attention is then performed only on the set of representative tokens, and the result is broadcast back to each window position to obtain the global contextual feature $X_{\mathrm{global}}$.

\subsubsection{Lesion-aware fusion}

In medical images, lesion regions require greater attention to local details. Background regions often rely more on global texture. Therefore, a lightweight convolutional gate is designed to generate a spatial weight map $M_{\mathrm{lesion}}$:

\begin{equation}
M_{\mathrm{lesion}}=\sigma\bigl(\Conv_{1\times1}(\GELU(\BatchNorm(\Conv_{1\times1}(X))))\bigr).
\label{eq:lesion-gate}
\end{equation}

The local and global representations are fused according to this weight map. A residual connection to the input feature gives the module output:

\begin{equation}
X_{\mathrm{fused}}=M_{\mathrm{lesion}}\odot X_{\mathrm{local}}+(1-M_{\mathrm{lesion}})\odot X_{\mathrm{global}}+X_{\mathrm{in}}.
\label{eq:fusion}
\end{equation}

\FloatBarrier
\subsection{Auxiliary Hierarchical Classification Head (AHCH)}

\begin{figure}[H]
\centering
\includegraphics[width=0.45\textwidth]{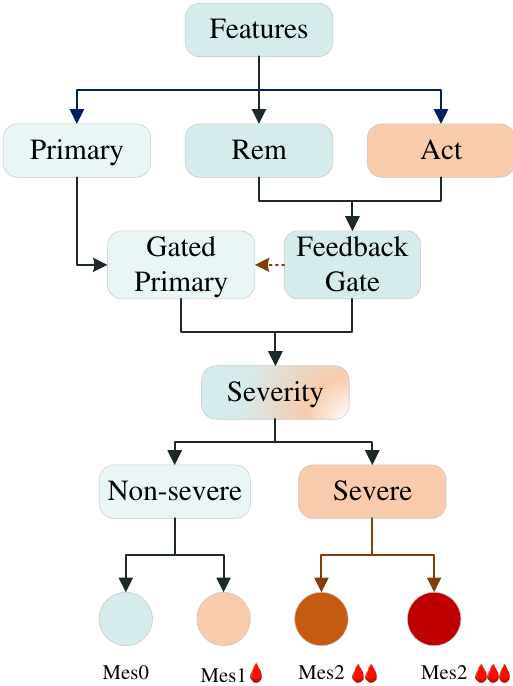}
\caption{Hierarchical Classification Head. The primary branch performs coarse severity discrimination, and the fine-grained classification output corrects the primary-branch representation through a feedback gate to obtain the final grade}\label{fig:hh}
\end{figure}

MES (0--3) has an ordinal structure, and large-span misclassification carries a higher clinical cost than adjacent-grade confusion. The Hierarchical Classification Head (Fig.~\ref{fig:hh}) is therefore used to provide an auxiliary ordinal constraint. It first performs coarse severity discrimination (non-severe vs. severe) and then outputs the final grade. Feedback correction is introduced to enhance coarse-to-fine consistency and reduce high-risk long-span errors.

Given feature $F$, the prediction of the fine-grained classification branch is used to generate the feedback coefficient:

\begin{equation}
g=\sigma\bigl(\operatorname{MLP}_{\mathrm{feedback}}(\operatorname{Concat}(P_{\mathrm{rem}},P_{\mathrm{act}}))\bigr).
\label{eq:feedback-gate}
\end{equation}
where $\operatorname{Concat}(\cdot)$ denotes concatenation. The gate value $g$ carries high-confidence information from the fine-grained classifier and modulates the primary-branch feature $F_{\mathrm{primary}}$ in a residual manner:

\begin{equation}
F_{\mathrm{primary}}^{\mathrm{corrected}}=F_{\mathrm{primary}}\cdot(1+\lambda\cdot g)+F_{\mathrm{primary}}.
\label{eq:primary-corrected}
\end{equation}
where, $\lambda$ is a scaling factor. This feedback interaction is intended to encourage hierarchical consistency while maintaining training stability. When the fine-grained branch assigns high confidence to high-grade categories, the corresponding severe representation in the primary branch can be strengthened, which may help reduce clinically undesirable long-span misclassification.

\section{Experiments and results}\label{sec:experiments}

\subsection{Datasets}\label{sec:datasets}

Experiments were conducted on two UC endoscopic image datasets, denoted Dataset A and Dataset B. Summary statistics are provided in Table~\ref{tab:dataset}.

Dataset A is a private UC colonoscopy image dataset obtained from the First Affiliated Hospital of Kunming Medical University. The images were acquired with a Fujinon electronic colonoscope system. Before model development, images with fecal contamination, pronounced halo artifacts, or severe blurring were excluded to reduce non-diagnostic visual interference. Each image was assigned an MES label by two expert annotators. Images for which the two annotators gave conflicting scores were excluded rather than forced into an adjudicated label, resulting in 5,780 valid images for the final analysis. Dataset A was divided into training, validation, and test sets at a ratio of 8:1:1.

Dataset B is the Labeled Images for Ulcerative Colitis (LIMUC) dataset \cite{ref23}. It contains 11,276 images from 1,043 colonoscopy examinations of 564 patients. To avoid patient-level information leakage, we followed the original patient-level split. The training/validation set contained 9,590 images from 479 patients (approximately 85\%), and the test set contained 1,686 images from 85 patients (approximately 15\%).

\begin{table}[htbp]
\caption{Statistics of Dataset A and Dataset B}\label{tab:dataset}
\centering
\footnotesize
\setlength{\tabcolsep}{4pt}
\begin{tabular}{@{}llccccc@{}}
\toprule
Dataset & Type & Total images & \multicolumn{1}{c}{Asymptomatic} & \multicolumn{3}{c}{Symptomatic} \\
\cmidrule(lr){4-4}\cmidrule(l){5-7}
 & & & MES=0 & MES=1 & MES=2 & MES=3 \\
\midrule
Dataset A & Private dataset & 5780 & 1847 & 1370 & 1571 & 992 \\
Dataset B & Public dataset & 11276 & 6105 & 3052 & 1254 & 865 \\
\botrule
\end{tabular}
\end{table}

\subsection{Evaluation metrics}

The proposed method was evaluated and compared using six quantitative metrics, defined as follows.

Accuracy (ACC) measures the proportion of correctly classified samples:

\begin{equation}
ACC=\frac{TP+TN}{TP+FP+FN+TN}.
\label{eq:acc}
\end{equation}

The Matthews Correlation Coefficient (MCC) measures the overall correlation between predicted and true labels and is particularly informative under class imbalance:

\begin{equation}
MCC=\frac{TP\times TN-FP\times FN}{\sqrt{(TP+FP)(TP+FN)(TN+FP)(TN+FN)}}.
\label{eq:mcc}
\end{equation}

Precision and recall measure the correctness and coverage of positive predictions, respectively:

\begin{equation}
Precision=\frac{TP}{TP+FP}.
\label{eq:precision}
\end{equation}

\begin{equation}
Recall=\frac{TP}{TP+FN}.
\label{eq:recall}
\end{equation}

The F1-score is the harmonic mean of precision and recall and reflects overall robustness:

\begin{equation}
F1=\frac{2\times Precision\times Recall}{Precision+Recall}.
\label{eq:f1}
\end{equation}

Quadratic weighted kappa (QWK) measures ordinal agreement between the predicted and true MES grades while assigning larger penalties to larger grade deviations:

\begin{equation}
\kappa_w=1-\frac{\sum_{i=0}^{K-1}\sum_{j=0}^{K-1}w_{ij}O_{ij}}{\sum_{i=0}^{K-1}\sum_{j=0}^{K-1}w_{ij}E_{ij}},
\label{eq:qwk}
\end{equation}
where $O$ and $E$ denote the observed and expected confusion matrices, respectively. The term $w_{ij}=(i-j)^2/(K-1)^2$ is the quadratic weight between grades $i$ and $j$.

In this four-class study, ACC was computed as overall multi-class accuracy. MCC was computed using the standard multi-class generalization. Precision, recall, and F1-score were macro-averaged metrics. Specifically, the above definitions were applied to each MES grade in a one-vs-rest manner. The resulting class-wise scores were then averaged over all grades. QWK was used to evaluate ordinal agreement across MES grades.

\subsection{Experimental setup}

The study was implemented in PyTorch and trained on an NVIDIA RTX 2080ti GPU. For comparability, all methods used unified settings. The input size was $224\times224$, the batch size was 32, and the training schedules were 100 and 60 epochs for Dataset A and Dataset B, respectively. The preprocessing pipeline strictly avoided information leakage. Channel-wise means and standard deviations were computed only on the training set and used consistently for normalization during training, validation, and testing. Lightweight augmentations were applied during training to improve generalization. These included random horizontal/vertical flipping (0.5/0.3), random rotation ($\pm20^{\circ}$), translation ($\pm10\%$), color jittering, probabilistic Gaussian blur (0.3), and random erasing (0.2).

\subsection{Ablation study}

To examine the contributions of SMM, MWA, and AHCH, ablation experiments were performed on Dataset A and Dataset B.

\subsubsection{Quantitative analysis}

\begin{table}[htbp]
\caption{Ablation results of UC-DiffuMambaNet on Dataset A (\%)}\label{tab:ablation-a}
\centering
\tiny
\begin{tabular*}{\textwidth}{@{\extracolsep{\fill}}lccccccccc@{}}
\toprule
Models & \multicolumn{9}{c}{Dataset A} \\
\cmidrule(l){2-10}
 & AHCH & MWA & SMM & ACC & MCC & QWK & Precision & Recall & F1-score \\
\midrule
Baseline & - & - & - & 88.37 & 84.29 & 93.04 & 88.09 & 88.05 & 88.01 \\
B+AHCH & \cmark & - & - & 89.41 & 85.72 & 95.43 & 89.25 & 89.06 & 89.08 \\
B+MWA & - & \cmark & - & 88.72 & 84.72 & 95.39 & 88.34 & 88.32 & 88.32 \\
B+SMM & - & - & \cmark & 89.93 & 86.38 & 94.92 & 90.06 & 89.07 & 89.46 \\
B+AHCH+MWA & \cmark & \cmark & - & 89.93 & 86.40 & 95.74 & 90.47 & 88.83 & 89.44 \\
B+AHCH+SMM & \cmark & - & \cmark & 90.45 & 87.10 & 95.89 & 90.33 & 89.76 & 89.97 \\
Ours(B+ALL) & \cmark & \cmark & \cmark & \textbf{91.49} & \textbf{88.49} & \textbf{96.39} & \textbf{91.56} & \textbf{90.48} & \textbf{90.93} \\
\botrule
\end{tabular*}
\end{table}

As shown in Table~\ref{tab:ablation-a}, all three components improved performance on Dataset A, but their effects were not identical. SMM was the strongest single component for ACC, MCC, precision, and F1-score. It increased ACC/MCC/F1-score from 88.37/84.29/88.01 to 89.93/86.38/89.46. This supports the role of token-level state propagation in capturing diffuse inflammatory evidence beyond isolated local texture. AHCH and MWA produced larger standalone gains in QWK (+2.39 and +2.35 percentage points, respectively) than SMM (+1.88 percentage points). This suggests that ordinal regulation and local--global context calibration mainly improved agreement consistency. Combining SMM with AHCH further improved ACC and MCC. The full model achieved the best ACC/MCC/QWK/F1-score of 91.49/88.49/96.39/90.93. These results indicate that SMM provided the main discriminative gain, while MWA contributed context calibration and AHCH contributed ordinal regulation.

\begin{table}[htbp]
\caption{Ablation results of UC-DiffuMambaNet on Dataset B (\%)}\label{tab:ablation-b}
\centering
\tiny
\begin{tabular*}{\textwidth}{@{\extracolsep{\fill}}lccccccccc@{}}
\toprule
Models & \multicolumn{9}{c}{Dataset B} \\
\cmidrule(l){2-10}
 & AHCH & MWA & SMM & ACC & MCC & QWK & Precision & Recall & F1-score \\
\midrule
Baseline & - & - & - & 77.22 & 62.36 & 85.48 & 71.44 & 70.31 & 70.78 \\
B+AHCH & \cmark & - & - & 76.81 & 62.40 & 84.41 & 70.09 & 72.09 & 70.94 \\
B+MWA & - & \cmark & - & 77.58 & 63.76 & 86.08 & 70.94 & 73.15 & 71.95 \\
B+SMM & - & - & \cmark & 78.47 & 64.26 & 85.83 & 73.21 & 71.62 & 72.29 \\
B+AHCH+MWA & \cmark & \cmark & - & 78.11 & 63.33 & 86.45 & 72.39 & 70.95 & 71.30 \\
B+AHCH+SMM & \cmark & - & \cmark & 79.12 & 65.32 & 85.90 & 73.54 & 72.33 & 72.91 \\
Ours(B+ALL) & \cmark & \cmark & \cmark & \textbf{80.01} & \textbf{66.89} & \textbf{87.60} & \textbf{74.58} & \textbf{73.82} & \textbf{74.19} \\
\botrule
\end{tabular*}
\end{table}

As shown in Table~\ref{tab:ablation-b}, Dataset B (LIMUC) was more challenging, with lower absolute scores for all methods. SMM again provided the strongest single-module improvement in ACC, MCC, precision, and F1-score. It increased ACC/MCC/F1-score by +1.25/+1.90/+1.51 percentage points over the baseline. MWA produced the largest standalone recall gain (+2.84 percentage points) and clear improvements in MCC and F1-score. This is consistent with its role in recalibrating heterogeneous local mucosal patterns using window-level global context. AHCH alone slightly reduced ACC and QWK but increased recall and F1-score, indicating that its standalone effect was unstable on LIMUC. The complete configuration nevertheless achieved the best overall ACC/MCC/QWK/F1-score of 80.01/66.89/87.60/74.19. This pattern suggests that coarse-to-fine regulation is most useful when supported by robust disease-aware backbone features.

\subsubsection{Confusion-matrix analysis}

\begin{figure}[H]
\centering
\includegraphics[width=1.0\textwidth]{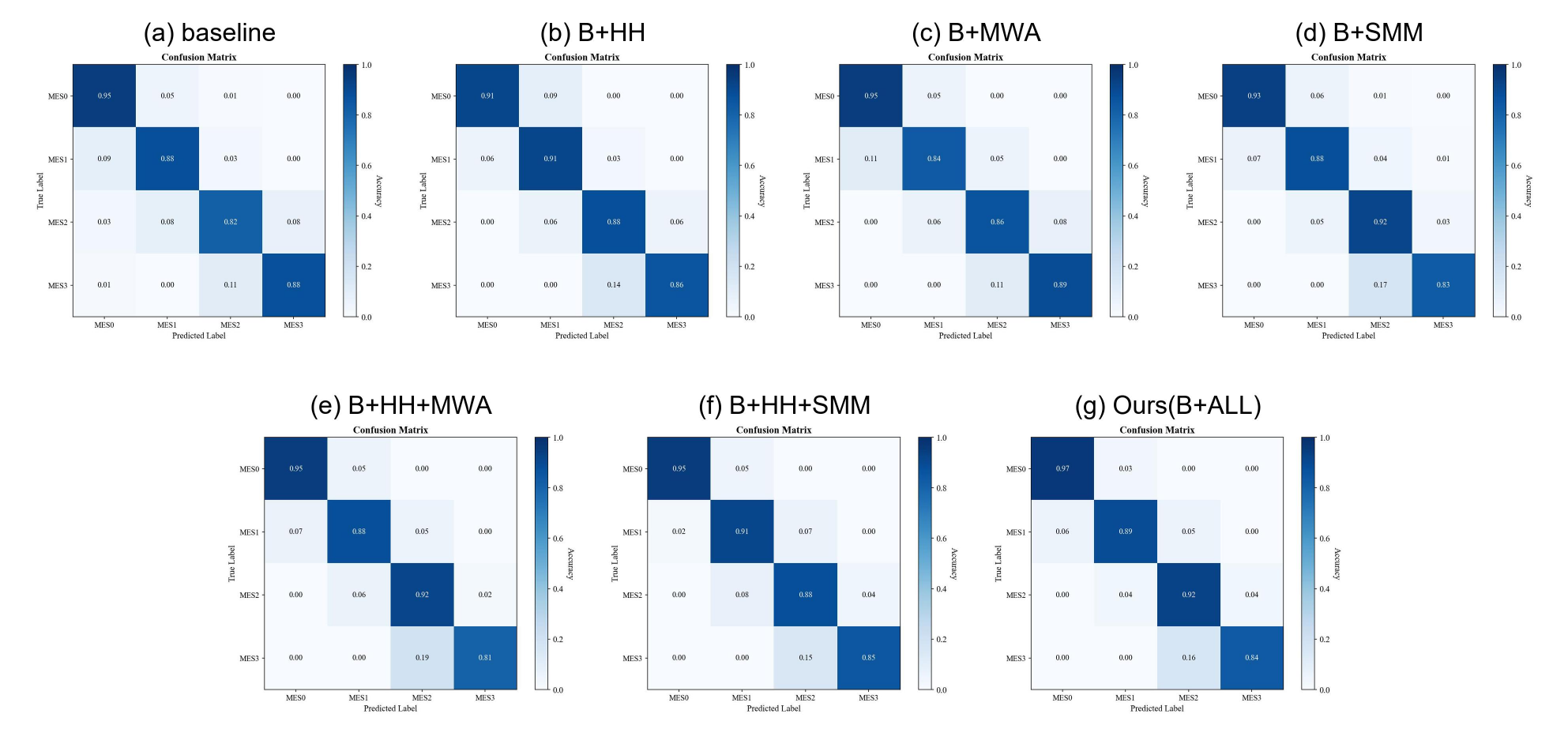}
\caption{Confusion matrices for the ablation study on Dataset A}\label{fig:cm-a}
\end{figure}

\begin{figure}[H]
\centering
\includegraphics[width=1.0\textwidth]{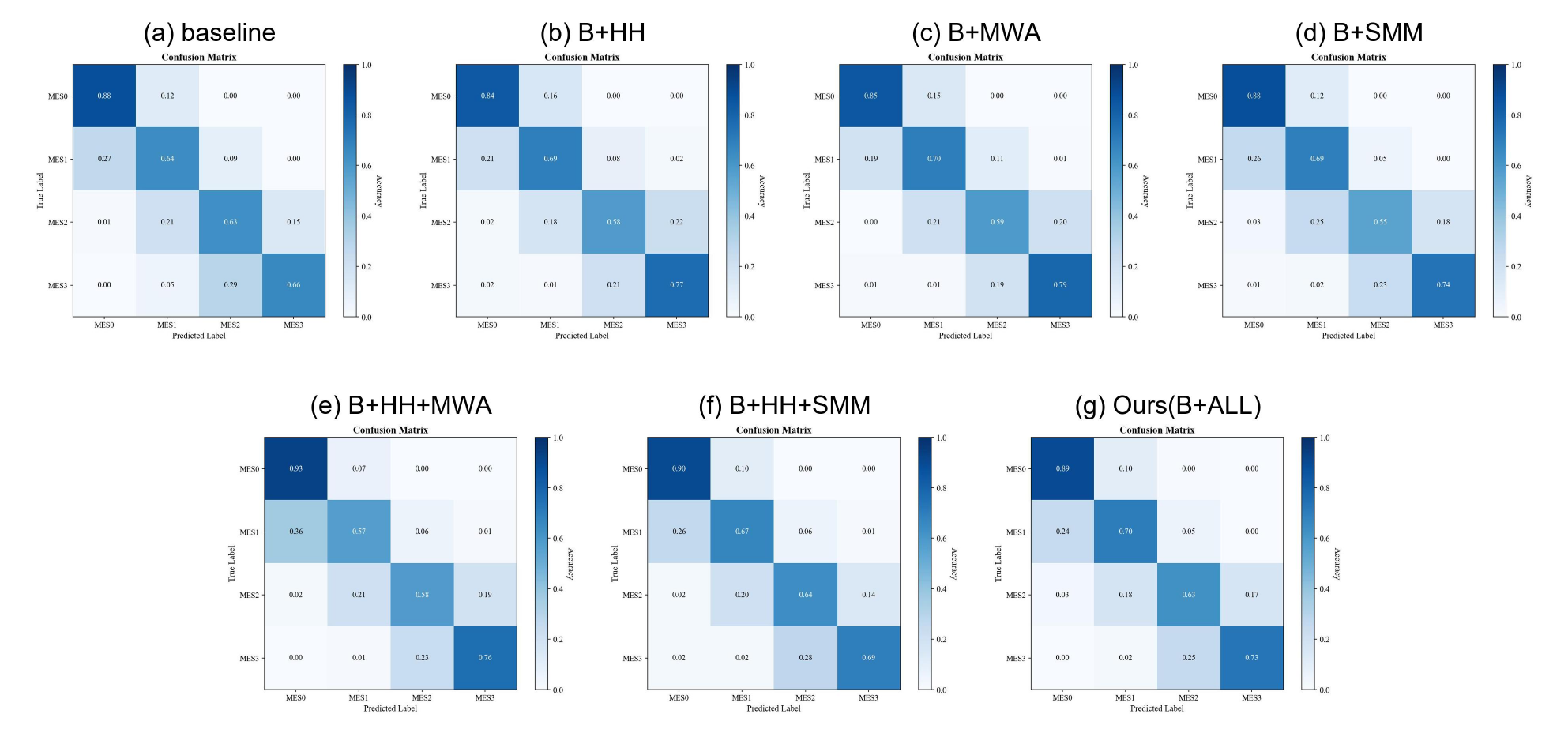}
\caption{Confusion matrices for the ablation study on Dataset B}\label{fig:cm-b}
\end{figure}

To further understand the influence of each module on error types, the row-normalized confusion matrices of Dataset A and Dataset B were compared (Figs.~\ref{fig:cm-a} and~\ref{fig:cm-b}). Both datasets showed error patterns consistent with the ordinal MES structure: errors were mainly concentrated between adjacent grades (MES0 vs. MES1, MES1 vs. MES2, and MES2 vs. MES3), whereas large-span cross-grade errors accounted for a relatively small proportion.

On Dataset A, the baseline showed evident confusion around the MES2/3 boundary (MES2 to MES3 = 0.08, MES3 to MES2 = 0.11). After introducing SMM, the diagonal value for MES2 increased from 0.82 to 0.92. MES2 to MES3 confusion also decreased from 0.08 to 0.03. This supports the value of maintaining attenuated inflammatory evidence across separated mucosal tokens for moderate inflammatory involvement. However, SMM did not uniformly improve all classes. MES3 to MES2 increased to 0.17, indicating that long-range state propagation alone may still produce conservative grading in some severe cases. The full model achieved the best aggregate metrics and increased the MES0 and MES2 diagonal values to 0.97 and 0.92, respectively. Severe cases still showed adjacent backward confusion (MES3 to MES2 = 0.16). Thus, the main benefit was not the elimination of all errors. Instead, residual errors were concentrated within clinically adjacent grades, with fewer extreme cross-grade mistakes.

On Dataset B, the main confusion occurred between MES1 and MES0 (baseline MES1 to MES0 = 0.27). MES3 also showed a backward prediction tendency (MES3 to MES2 = 0.29). MWA gave the clearest class-level improvement in this matrix, increasing the diagonal values of MES1 and MES3 to 0.70 and 0.79, respectively. This agrees with the design of MWA. Local windows refine small hemorrhagic or erosive details, while representative-token communication reduces window fragmentation under variable viewpoints. The full model obtained the best overall metrics in Table~\ref{tab:ablation-b}. Its remaining errors were mainly located near adjacent MES boundaries, which is consistent with the borderline nature of many LIMUC cases. These results indicate that the proposed modules reduce the overall error burden while preserving ordinal consistency under heterogeneous public-dataset conditions.

\subsubsection{Heatmap analysis}

\begin{figure}[H]
\centering
\includegraphics[width=1.0\textwidth]{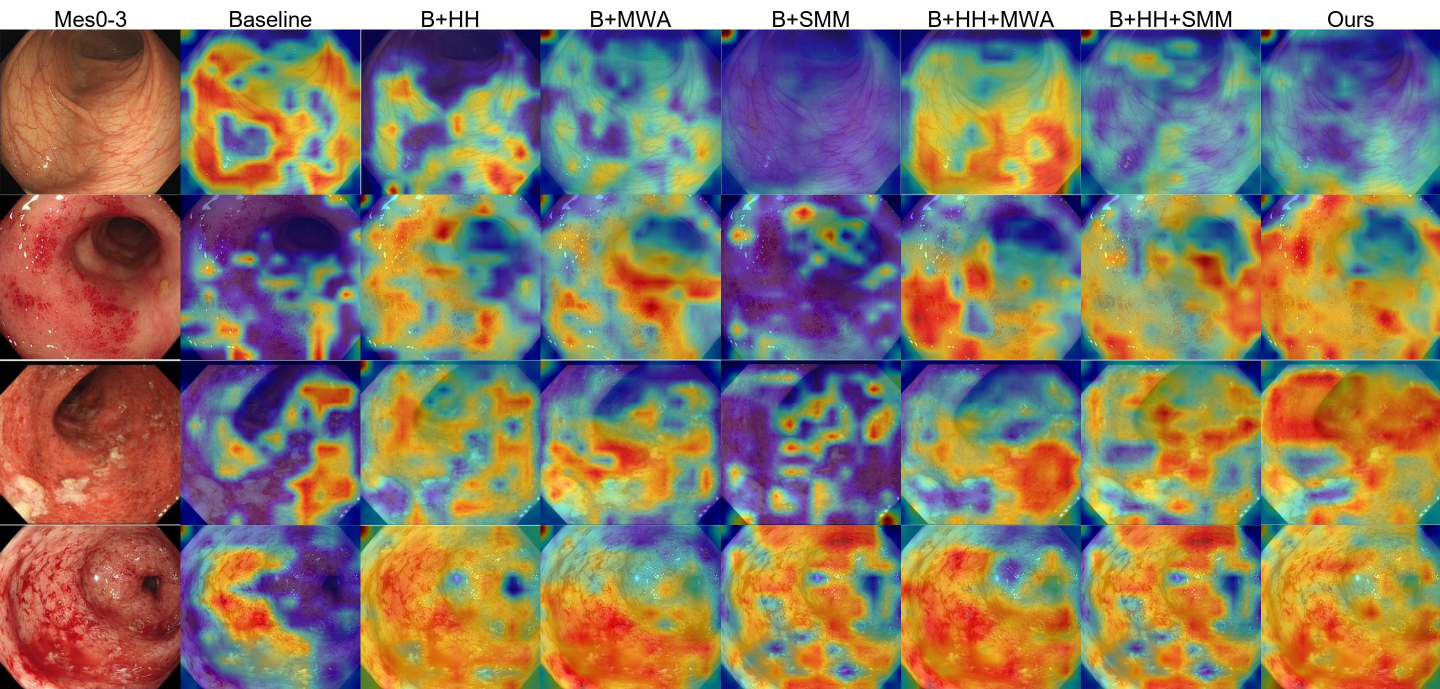}
\caption{Visualization of ablation experiments on Dataset A}\label{fig:gradcam-ablation-a}
\end{figure}

Figure~\ref{fig:gradcam-ablation-a} compares Grad-CAM responses under different ablation settings on Dataset A. The visualizations should be interpreted as qualitative evidence rather than causal proof, but they help explain the quantitative trends. In the low-grade row, the baseline produced broad activation around the mucosal wall and luminal edge, whereas the full model responded more conservatively to mucosal texture and vascular-pattern changes. In the row with erythematous and bleeding mucosa, the full model placed stronger responses on the red inflamed surface and the surrounding mucosa rather than on the central lumen. In the higher-grade rows with ulceration, exudate, and diffuse bleeding, SMM-containing models covered both lesion cores and adjacent inflamed mucosa. Some non-SMM variants instead produced fragmented hotspots or drifted toward image margins. This supports the interpretation that SMM helps preserve inflammation-related activation across visually discontinuous regions instead of treating each hotspot as an isolated cue.

\begin{figure}[H]
\centering
\includegraphics[width=1.0\textwidth]{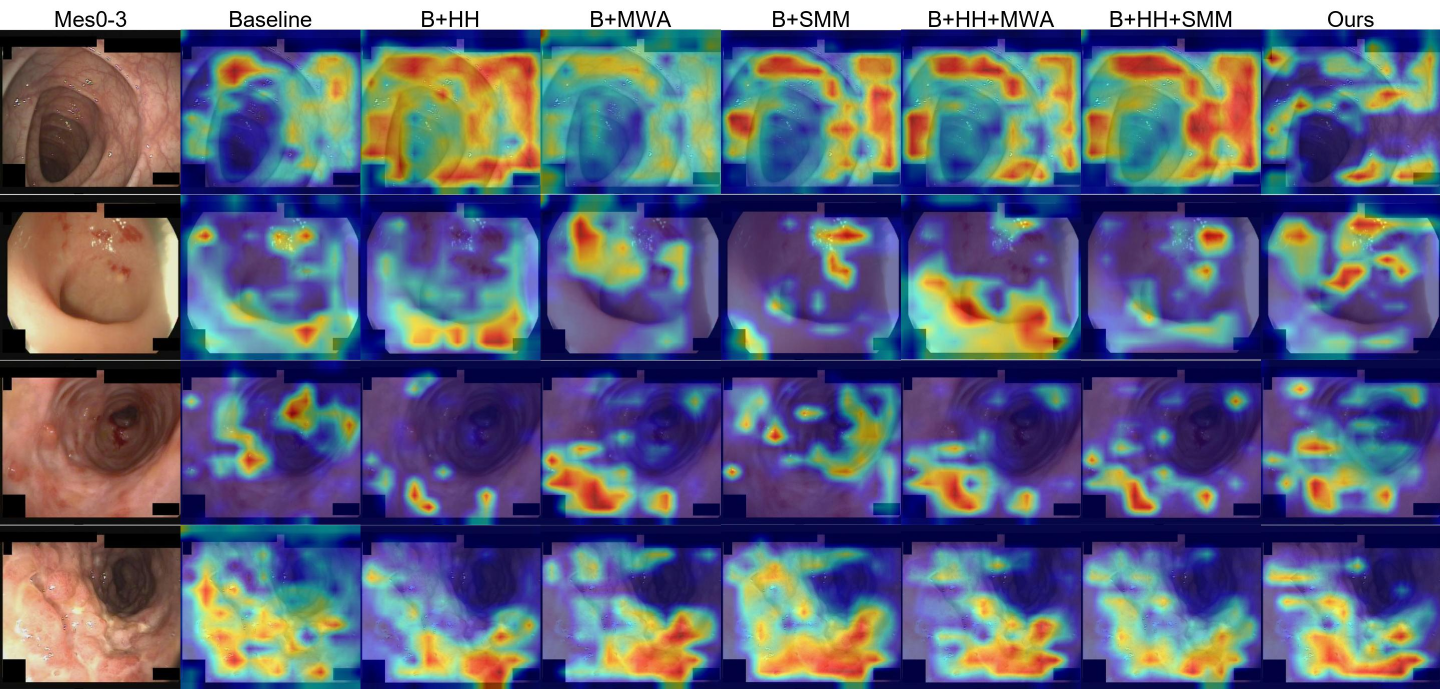}
\caption{Visualization of ablation experiments on Dataset B}\label{fig:gradcam-ablation-b}
\end{figure}

Figure~\ref{fig:gradcam-ablation-b} shows the corresponding Grad-CAM results on Dataset B. The images contain black borders, stronger illumination variation, and more heterogeneous viewpoints. Several ablated models activated frame regions, dark luminal areas, or isolated reflective points. MWA tended to sharpen responses around small hemorrhagic or erosive foci. SMM expanded responses along broader mucosal surfaces. The full model more often combined these two behaviors. In rows with small red lesions, hotspots were aligned with focal bleeding and nearby mucosa. In rows with diffuse or low-contrast inflammation, responses spread along the involved mucosal surface instead of being restricted to a single patch. Although occasional border-related activation was still observed on LIMUC, the full model showed improved focus on clinically relevant mucosal regions under complex public-dataset conditions.

\FloatBarrier

\subsection{Comparison experiments}

\subsubsection{Quantitative analysis}

Tables~\ref{tab:compare-a} and~\ref{tab:compare-b} summarize the performance of UC-DiffuMambaNet and multiple comparison methods on the two datasets. In addition to ACC, particular attention was paid to MCC, QWK, and F1-score. MCC is more robust to class distribution, QWK reflects ordinal agreement, and F1-score integrates precision and recall. These metrics better characterize consistency and discriminative quality in four-class MES grading.

\begin{table}[htbp]
\caption{Comparison results of UC-DiffuMambaNet on Dataset A (\%)}\label{tab:compare-a}
\centering
\small
\begin{tabular*}{\textwidth}{@{\extracolsep{\fill}}lcccccc@{}}
\toprule
Models & \multicolumn{6}{c}{Dataset A} \\
\cmidrule(l){2-7}
 & ACC & MCC & QWK & Precision & Recall & F1-score \\
\midrule
Inception-v4\cite{ref5} & 85.47 & 80.55 & 92.87 & 85.17 & 84.87 & 84.48 \\
HCFNN\cite{ref14} & 84.69 & 79.26 & 92.45 & 85.08 & 82.63 & 83.43 \\
Swin-B\cite{ref16} & 86.63 & 82.02 & 93.01 & 87.30 & 84.73 & 85.53 \\
UC-NFNet\cite{ref12} & 86.05 & 81.14 & 92.95 & 86.14 & 84.41 & 85.02 \\
CB-HRNet\cite{ref13} & 87.89 & 83.59 & 93.74 & 88.51 & 87.14 & 87.10 \\
MedMamba\cite{ref21} & 84.65 & 80.12 & 92.63 & 85.21 & 82.37 & 85.12 \\
VMamba\cite{ref19} & 86.29 & 82.36 & 93.07 & 87.85 & 84.52 & 85.58 \\
MambaVision\cite{ref22} & 88.37 & 84.29 & 93.04 & 88.09 & 88.05 & 88.01 \\
UC-DiffuMambaNet(Ours) & \textbf{91.49} & \textbf{88.49} & \textbf{96.39} & \textbf{91.56} & \textbf{90.48} & \textbf{90.93} \\
\botrule
\end{tabular*}
\end{table}

On Dataset A (Table~\ref{tab:compare-a}), UC-DiffuMambaNet achieved the best values for all six metrics. MambaVision was the closest baseline for ACC, MCC, recall, and F1-score, whereas CB-HRNet was the closest baseline for QWK. Compared with MambaVision, UC-DiffuMambaNet improved ACC, MCC, QWK, and F1-score by +3.12, +4.20, +3.35, and +2.92 percentage points, respectively. Compared with CB-HRNet, the corresponding gains were +3.60, +4.90, +2.65, and +3.83 percentage points. Because MambaVision is the direct backbone baseline, these gains indicate that replacing generic visual mixing with lesion-enhanced state propagation and local--global window attention improved both overall discrimination and ordinal agreement on the private clinical dataset.

\begin{table}[htbp]
\caption{Comparison results of UC-DiffuMambaNet on Dataset B (\%)}\label{tab:compare-b}
\centering
\small
\begin{tabular*}{\textwidth}{@{\extracolsep{\fill}}lcccccc@{}}
\toprule
Models & \multicolumn{6}{c}{Dataset B} \\
\cmidrule(l){2-7}
 & ACC & MCC & QWK & Precision & Recall & F1-score \\
\midrule
Inception-v4\cite{ref5} & 76.75 & 61.86 & 84.96 & 70.83 & 70.78 & 70.76 \\
HCFNN\cite{ref14} & 74.08 & 57.37 & 81.83 & 66.87 & 68.83 & 67.73 \\
Swin-B\cite{ref16} & 77.70 & 62.47 & 85.41 & 72.84 & 70.29 & 70.69 \\
UC-NFNet\cite{ref12} & 76.63 & 60.96 & 84.81 & 70.57 & 69.62 & 69.98 \\
CB-HRNet\cite{ref13} & 78.29 & 63.93 & 86.52 & 73.78 & 73.27 & 73.35 \\
MedMamba\cite{ref21} & 72.18 & 54.37 & 80.43 & 66.88 & 67.84 & 67.15 \\
VMamba\cite{ref19} & 78.00 & 63.46 & 86.35 & 72.88 & 72.21 & 72.50 \\
MambaVision\cite{ref22} & 77.22 & 62.36 & 85.48 & 71.44 & 70.31 & 70.78 \\
UC-DiffuMambaNet(Ours) & \textbf{80.01} & \textbf{66.89} & \textbf{87.60} & \textbf{74.58} & \textbf{73.82} & \textbf{74.19} \\
\botrule
\end{tabular*}
\end{table}

On Dataset B (Table~\ref{tab:compare-b}), overall performance was lower because LIMUC contains more heterogeneous imaging conditions and patient variability. UC-DiffuMambaNet nevertheless achieved the best values for all six metrics. CB-HRNet was the strongest non-proposed method for ACC, MCC, QWK, precision, recall, and F1-score. Relative to CB-HRNet, UC-DiffuMambaNet improved ACC/MCC/QWK/F1-score by +1.72/+2.96/+1.08/+0.84 percentage points. Relative to MambaVision, the gains were larger for MCC and QWK (+4.53 and +2.12 percentage points). This suggests that the proposed modules were particularly helpful for class-balanced correlation and ordinal agreement on the public dataset. The smaller margin over CB-HRNet also shows that LIMUC remains a harder external setting. Architecture-level improvements reduce, but do not remove, dataset-induced ambiguity.

\subsubsection{Model complexity analysis}

Table~\ref{tab:complexity} reports the number of parameters and floating-point operations (FLOPs) with an input size of $224\times224$. UC-DiffuMambaNet used 42.2M parameters and 4.9G FLOPs. Compared with the MambaVision backbone, this corresponds to a moderate parameter increase introduced by the proposed modules, while FLOPs remained close (4.9G vs. 4.5G). The model was also lighter than Swin-B and CB-HRNet in FLOPs, indicating that the accuracy gains were not obtained by simply increasing computational cost.

\begin{table}[htbp]
\caption{Model complexity analysis}\label{tab:complexity}
\centering
\small
\begin{tabular}{@{}lcc@{}}
\toprule
Models & Params(M) & FLOPs(G) \\
\midrule
Inception-v4 \cite{ref5} & 45.5 & 6.1 \\
HCFNN \cite{ref14} & 159.2 & \textbf{3.0} \\
Swin-B \cite{ref16} & 87.8 & 15.4 \\
UC-NFNet \cite{ref12} & 42.4 & 4.4 \\
CB-HRNet \cite{ref13} & 46.8 & 8.9 \\
MedMamba \cite{ref21} & 47.1 & 7.4 \\
VMamba \cite{ref19} & \textbf{31.0} & 4.9 \\
MambaVision \cite{ref22} & 31.8 & 4.5 \\
UC-DiffuMambaNet(Ours) & 42.2 & 4.9 \\
\botrule
\end{tabular}
\end{table}

\subsubsection{Heatmap analysis}

\begin{figure}[H]
\centering
\includegraphics[width=1.0\textwidth]{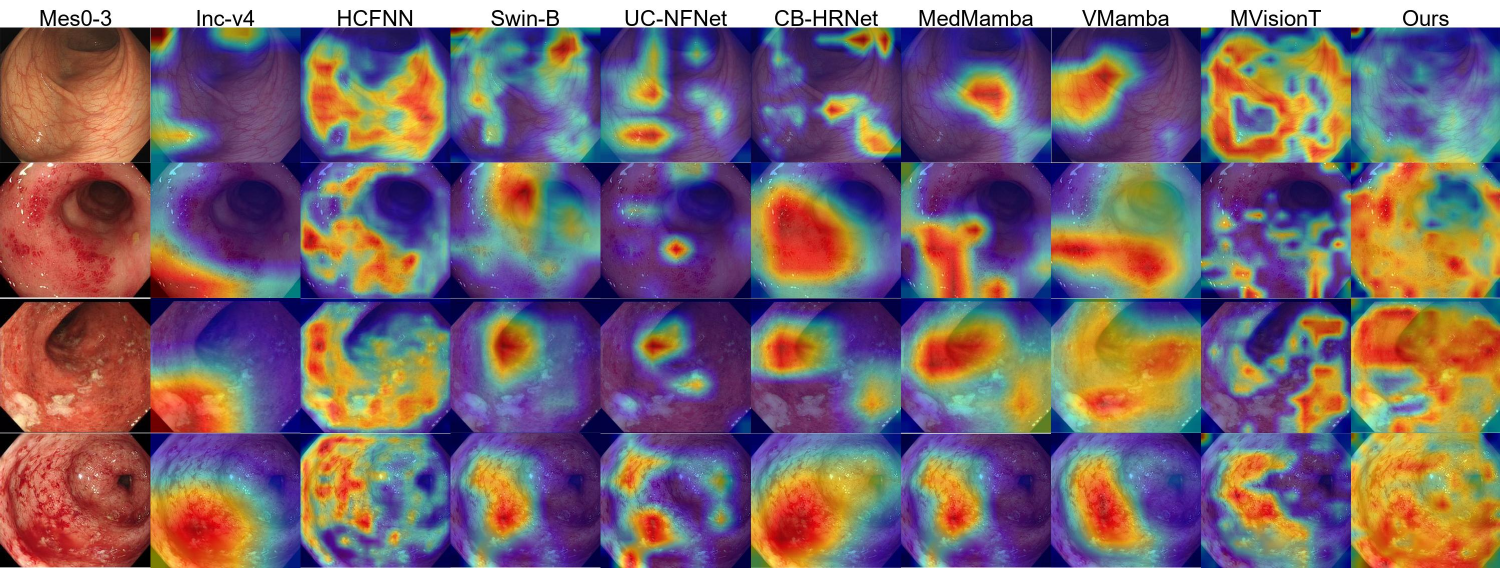}
\caption{Visualization of comparison experiments on Dataset A}\label{fig:gradcam-compare-a}
\end{figure}

Figure~\ref{fig:gradcam-compare-a} shows clear differences in attention distributions among the comparison methods on Dataset A. CNN-based methods, such as Inception-v4 and HCFNN, were more prone to broad responses or attention to margins and dark regions in some samples, and the consistency between hotspots and lesion morphology was insufficient. Swin-B produced relatively concentrated local responses, but in samples with diffuse inflammatory involvement, cross-region cues were often divided into fragmented hotspots. UC-NFNet and CB-HRNet focused on obvious lesions in some samples, but their joint coverage of lesion cores and surrounding diffuse congestion was less stable. SSM/Mamba methods, including MedMamba, VMamba, and MambaVision, tended to show region-level aggregation, but hotspot drift or block-like noise still appeared under complex backgrounds. UC-DiffuMambaNet showed a more continuous response pattern across lesion cores and nearby mucosal changes.

\begin{figure}[H]
\centering
\includegraphics[width=1.0\textwidth]{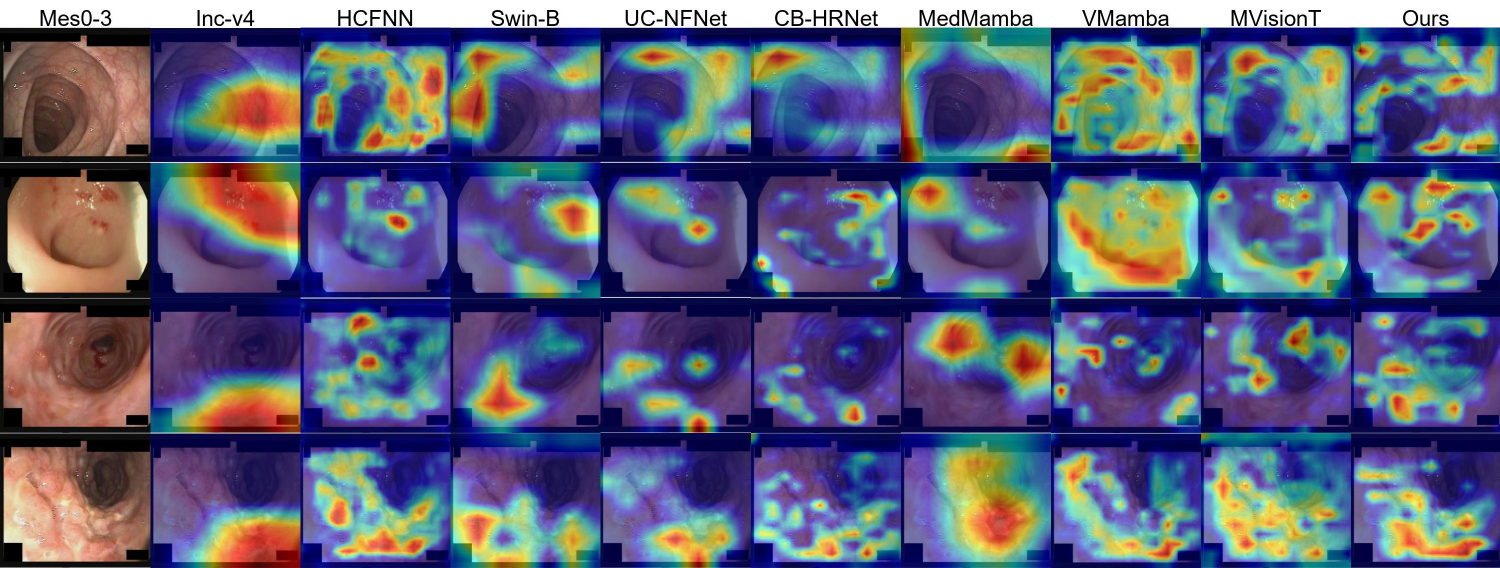}
\caption{Visualization of comparison experiments on Dataset B}\label{fig:gradcam-compare-b}
\end{figure}

Figure~\ref{fig:gradcam-compare-b} further illustrates the behavior of different methods on Dataset B, where illumination, viewpoint, and background variation were stronger. Several comparison methods showed margin activation, dark-region responses, fragmented hotspots, or block-like noise. UC-DiffuMambaNet produced relatively more consistent Grad-CAM responses. In low-grade samples, attention was mainly located around mucosal texture changes. In middle- and high-grade samples, hotspots covered ulcers and erosions and extended to surrounding diffuse inflammatory regions, indicating cooperative use of local details and broader mucosal context. Although occasional border-related responses remained, the model was less dominated by black borders, luminal dark areas, or specular reflections, supporting the quantitative advantages reported above.

\FloatBarrier

\section{Discussion}\label{sec:discussion}

The main findings indicate that diffusion-aware representations improve UC endoscopic severity grading. Severity Mamba Mixer (SMM) contributed the largest single-module gain for most discrimination metrics on both datasets. The full model also outperformed CNN, window-attention, and visual SSM baselines in ACC, QWK, and F1-score. On Dataset A, the full model achieved an ACC of 91.5\%, a QWK of 96.4\%, and an F1-score of 90.9\%. On Dataset B, the corresponding values were 80.0\%, 87.6\%, and 74.2\%. These results support the core hypothesis of this study. Because UC inflammation is spatially diffuse and accumulative, explicit inflammatory evidence propagation can capture clinically relevant cues that local textures or generic long-range models might miss.

The dual-time-constant SSM provides a reasonable mechanism for improvement. The short-time-constant path preserves local high-frequency features, including ulcer edges, erosions, and vascular texture changes. The long-time-constant path maintains an attenuated memory of lesion-enhanced tokens. Therefore, when the visual response becomes weak or discontinuous along the token sequence, the inflammatory state is not abruptly erased. Instead, it gradually decays and can still contribute to later positions. This allows the model to represent a spreading tendency from lesion cores toward surrounding mucosa. It also helps avoid treating colonoscopy images as isolated discriminative blocks. This disease-driven state propagation helps explain why the gains were most evident in MCC, QWK, and F1-score, which are sensitive to class balance and ordinal consistency.

Medical Window Attention (MWA) provides complementary local and global context modeling. In Dataset B (LIMUC), where illumination, viewpoint, and patient variability are greater, MWA contributed gains in QWK, recall, and F1-score. In Dataset A, its most prominent independent effect was an increase in QWK. These results are consistent with its design. Local window attention refines boundaries and fine-grained textures, while representative-token interaction exchanges context among windows. When SMM is combined with MWA, the model addresses both disease-scale inflammatory continuity and detailed lesion refinement.

The Hierarchical Classification Head (AHCH) provides auxiliary coarse-to-fine consistency regulation. It first distinguishes severe from non-severe cases and then refines the MES grade through feedback correction. This encourages logical relationships between adjacent grades during training and may reduce the risk of long-span misclassification. Its standalone effect was dataset-dependent. It improved QWK clearly on Dataset A but was less stable on LIMUC. Its best performance appeared when combined with SMM and MWA, where robust features and hierarchical constraints were available simultaneously.

Confusion matrix analysis indicates that most residual errors were concentrated between adjacent MES grades. This is generally preferable to long-span misclassification in an ordinal grading task. Grad-CAM visualizations showed more focused attention on lesion cores and surrounding diffuse inflammation regions. However, some activation on borders and non-mucosal dark areas remained in LIMUC. This residual failure pattern is clinically plausible because borderline MES1/MES2 and MES2/MES3 cases often depend on subtle extent, bleeding, and ulceration cues. The more challenging conditions in Dataset B explain the lower overall metrics compared with Dataset A. Even so, the model maintained consistent ordinal behavior across both datasets.

This study still has limitations. Dataset A consists of single-center static endoscopy images. Dataset B is public and more heterogeneous, but it was also evaluated retrospectively. Images with conflicting labels in Dataset A were excluded. This improved label reliability but may have reduced the number of borderline cases. Grad-CAM provides qualitative localization evidence but cannot prove causal reasoning. In addition, the model was evaluated on image-level grading rather than real-time video streams or reader-assistance workflows. Overall, UC-DiffuMambaNet demonstrates promising classification performance and ordinal consistency under different conditions. Multicenter prospective validation and reader-comparison studies are still required before clinical deployment.

\section{Conclusion}\label{sec:conclusion}

This study presented UC-DiffuMambaNet, a diffusion-aware Mamba--attention network for Mayo endoscopic severity grading in UC. Its main contribution is the dual-time-constant SSM in Severity Mamba Mixer (SMM). This module preserves short-range lesion texture and propagates attenuated inflammatory evidence across weak or visually discontinuous token positions. MWA further refines local lesion details and exchanges cross-window context through representative tokens. AHCH provides an auxiliary ordinal constraint against clinically undesirable long-span misclassification.

On a private clinical dataset and the public LIMUC dataset, UC-DiffuMambaNet achieved the best ACC, MCC, QWK, and F1-score among the evaluated methods. These retrospective results suggest that disease-driven diffusion modeling is a useful direction for computer-aided UC endoscopic assessment, particularly for reducing non-ordinal and long-span misclassification. Multicenter prospective validation and reader-comparison studies are still required before clinical deployment.

\backmatter

\section*{Declarations}

\bmhead*{Funding}
This research was supported by  the Biomedical Special Project of Yunnan Province Science and Technology Plan (grant no. 202402AJ310057), the Yunnan Province Innovation Team Plan (grant no. 202305AS350028), and the Yunnan Key Laboratory of Precision Diagnosis and Treatment of Chest Diseases with Medical Engineering Integration (grant no. 202449CE340026). 

\bmhead*{Competing interests}
The authors have no relevant financial or non-financial interests to disclose.

\bmhead*{Ethics approval}
This study was approved by the Ethics Committee of the First Affiliated Hospital of Kunming Medical University. Throughout this research, the authors adhered to relevant ethical guidelines and regulations for the use of medical image data. Dataset A was obtained through legitimate institutional authorization and consisted of anonymized UC colonoscopy images from which personally identifiable information had been removed before analysis. The public LIMUC dataset was used in accordance with its data-use conditions.

\bmhead*{Consent to participate}
Consent to participate was not required because this study used only anonymized retrospective image data and involved no direct patient contact, additional clinical intervention, or disclosure of patient privacy. During data collection and processing, information that could potentially identify patients was removed or encrypted, and researchers involved in data processing were required to protect confidential information.

\bmhead*{Consent for publication}
Not applicable. The manuscript contains no identifiable individual information or identifiable patient images.

\bmhead*{Data availability}
The public LIMUC dataset is available at \url{https://doi.org/10.5281/zenodo.5827695}. The private UC endoscopic image dataset is not publicly released because of institutional data-protection requirements. De-identified derived data may be made available from the corresponding author on reasonable request and subject to institutional approval.

\bmhead*{Code availability}
The code may be made available from the corresponding author on reasonable request.

\bmhead*{Author contributions}
Pan Ma: conceptualization, methodology, software, formal analysis, and writing - original draft. Hao Zhou: validation, visualization, and writing - review and editing. Hao Wu: data curation and resources. Guowu Yuan and Yi Li: supervision, project administration, and writing - review and editing. All authors read and approved the final manuscript.

\end{document}